\documentclass[sn-nature,pdflatex]{sn-jnl}%

\usepackage{graphicx}%
\usepackage{multirow}%
\usepackage{amsmath,amssymb,amsfonts}%
\usepackage{amsthm}%
\usepackage{mathrsfs}%
\usepackage[title]{appendix}%
\usepackage{xcolor}%
\usepackage{textcomp}%
\usepackage{manyfoot}%
\usepackage{booktabs}%
\usepackage{algorithm}%
\usepackage{algorithmicx}%
\usepackage{algpseudocode}%
\usepackage{listings}%

\theoremstyle{thmstyleone}%

\theoremstyle{thmstyletwo}%

\theoremstyle{thmstylethree}%

\unnumbered%

\begin{document}

\title{Agreement of chest CT report metrics with radiologist-adjudicated errors}

\author[1,2]{\fnm{Hanbin} \sur{Ko}}

\author[3]{\fnm{Rong} \sur{Yang}}

\author[4]{\fnm{Ji Young} \sur{Lee}}

\author*[4,5]{\fnm{Dongheon} \sur{Lee}}\email{dhlee13@snu.ac.kr}

\author*[4,6]{\fnm{Chang Min} \sur{Park}}\email{morphius@snu.ac.kr}

\affil[1]{\orgdiv{Interdisciplinary Program in Bioengineering},
\orgname{Seoul National University Graduate School},
\orgaddress{\city{Seoul}, \country{Republic of Korea}}}

\affil[2]{\orgdiv{Integrated Major in Innovative Medical Science},
\orgname{Seoul National University Graduate School},
\orgaddress{\city{Seoul}, \country{Republic of Korea}}}

\affil[3]{\orgdiv{Department of Radiology},
\orgname{The First Affiliated Hospital, Zhejiang University School of Medicine},
\orgaddress{\city{Hangzhou}, \country{China}}}

\affil[4]{\orgdiv{Department of Radiology},
\orgname{Seoul National University College of Medicine, Seoul National University
Hospital},
\orgaddress{\city{Seoul}, \country{Republic of Korea}}}

\affil[5]{\orgdiv{Interdisciplinary Program in Artificial Intelligence},
\orgname{Seoul National University},
\orgaddress{\city{Seoul}, \country{Republic of Korea}}}

\affil[6]{\orgdiv{Institute of Medical and Biological Engineering},
\orgname{Seoul National University Medical Research Center},
\orgaddress{\city{Seoul}, \country{Republic of Korea}}}

\abstract{\unboldmath Claims of progress in radiology report generation rest on automated metrics rather than radiologist review. It remains unclear whether these metrics, most validated on chest radiographs, follow clinical errors in chest computed tomography (CT) reports, which can contain errors of different consequence and are written as structured templates and free prose. We present CERA-Bench, 200 chest CT report pairs with 489 radiologist-adjudicated errors labeled by category, anatomic region, and criticality, each reference presented in structured and prose form with identical content. Across 16 existing metrics, agreement with adjudicated error counts reached at most Kendall $\tau = 0.58$. Within this limited agreement, most metrics followed critical errors less closely than minor errors and changed their scores when only the reference format changed, and several reported errors on pairs with identical content. A simple fine-tuned baseline reached $\tau = 0.78$, showing these properties are attainable. CERA-Bench and the baseline are publicly released.}

\maketitle

\section{Introduction}\label{sec:intro}

\begin{figure}[t]
\centering
\includegraphics[width=\linewidth]{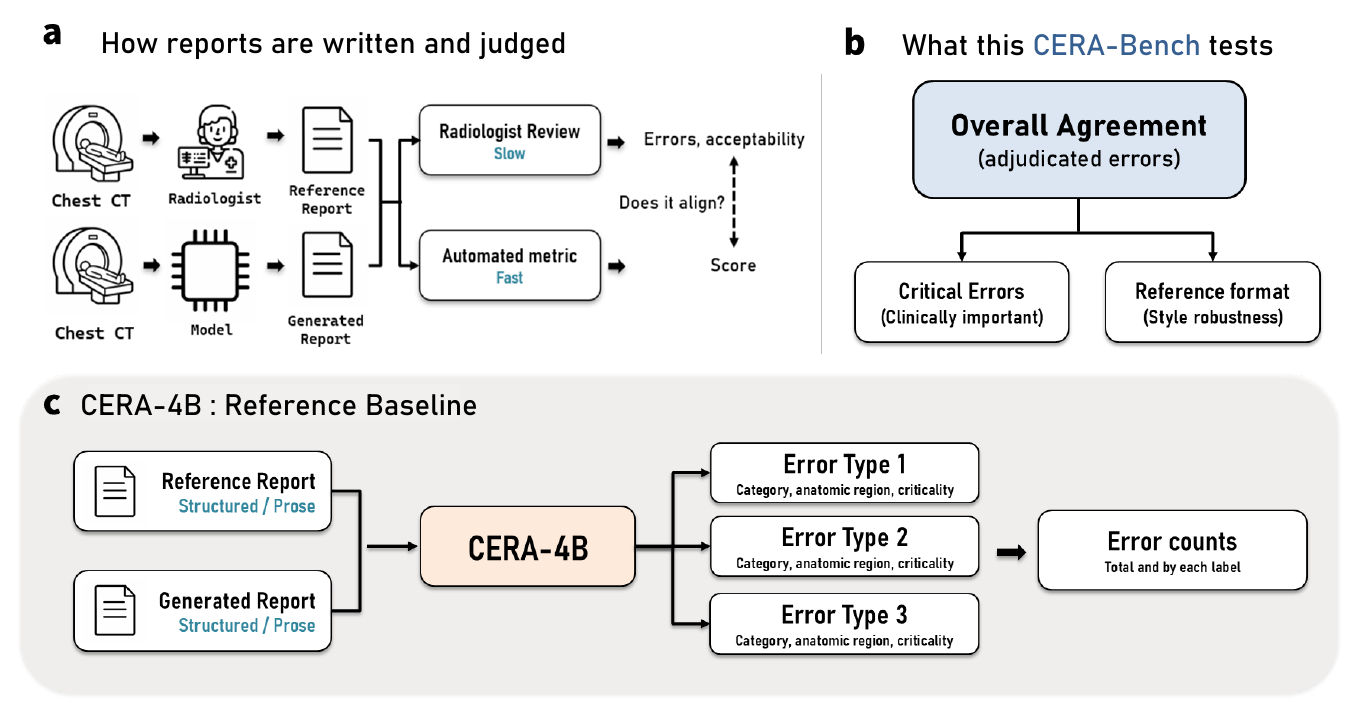}
\caption{\textbf{Automated evaluation of chest CT reports and the tests of this study.} \textbf{a}. A radiologist and a model each write a report from a chest CT. Radiologist review can judge the errors in a generated report but cannot be repeated for every model, so development relies on automated metrics that return a score. \textbf{b}. The main test is agreement with adjudicated errors, with two further tests under it: critical errors and reference format. \textbf{c}. CERA-4B, the reference baseline, takes a generated report and a structured or prose reference and outputs each error with its category, anatomic region, and criticality, from which error counts are obtained.}
\label{fig:concept}
\end{figure}

Recent vision-language models can draft a complete radiology report from an image rather than only detect individual abnormalities.\cite{yu2023,tanno2025,phadke2026} Report generation was developed first on chest radiographs, for which large paired image and report collections have long existed,\cite{mimiccxr} and since the release of CT-RATE many report generators for chest computed tomography (CT) have been developed.\cite{ctrate,reg2rg,hulumed,lee2025,zhong2025} One objective measure of a generated report is the number of clinically significant errors it contains, which radiologists have scored when reviewing generated reports.\cite{yu2023,tanno2025} Such review does not scale to the pace at which generators are built, so development relies on automated metrics that score a generated report against a radiologist-written reference.\cite{yu2023,soni2026,medval,tam2024} Each metric therefore needs to be tested for whether its scores reflect clinical errors or differences in wording (Fig.~\ref{fig:concept}a).

Existing metrics compare reports in several ways. Lexical metrics such as BLEU and ROUGE measure word overlap,\cite{bleu,rouge} embedding metrics such as BERTScore compare meaning in a learned vector space,\cite{bertscore} entity metrics such as RadGraph and RaTEScore compare the clinical findings extracted from each report,\cite{radgraph,ratescore} and metrics such as GREEN, CRIMSON, and MedVAL use large language models, or LLMs, to count errors or validate the report.\cite{green,crimson,medval,croxford2025} Apart from RaTEScore and MedVAL, which were also validated on other imaging modalities or other clinical text,\cite{ratescore,medval} most of the metrics designed for radiology were validated against radiologists on chest radiograph reports, most often on ReXVal.\cite{yu2023,green,crimson}

Chest CT reports describe more findings in a larger vocabulary, and metrics built on chest radiograph label sets, such as F1CheXbert, cover only part of that content.\cite{chexbert} Far fewer metrics have been designed for CT, among them an abnormality-label F1 score built on a CT-RATE report classifier\cite{ctrate,radbert} and the question-answering metric CT-FineBench.\cite{ctfinebench} CTest-Metric compared metrics with clinician ratings of CT reports and tested them with graded synthetic errors and paraphrased candidates.\cite{ctestmetric} However, to our knowledge, no study has tested these metrics against a chest CT standard in which a radiologist adjudicates each individual error and assigns its clinical criticality.

A metric that stands in for radiologists needs three properties. First and most important, a report with more clinical errors should receive a worse score. Second, a metric should detect minor errors as well, but critical errors, which can change patient management, matter more, so it should follow them at least as closely as minor errors. A chest CT report covers many organs, such as the lungs, heart, and bones, and can contain several errors of different clinical weight, so a metric can correlate with the total while following the minor errors.\cite{asgari2025,evans2024} Third, it should be robust to reporting style, because a metric that responds to style cannot measure the first two properties reliably. Chest CT reports are written both as structured templates and as free prose, and structured reporting is growing: professional societies recommend it,\cite{esr2023} LLMs convert free-text reports into structured form,\cite{adams2023} and recent report-generation datasets are built on structured reports.\cite{srrbert} Such a metric penalizes a generator for style rather than for clinical error, and it can report errors when a candidate states the same findings in different words.

The contributions of this study are as follows. (1) We present CERA-Bench, an error-level benchmark for chest CT report metrics. It pairs CT-RATE reference reports\cite{ctrate} with candidates whose errors are adjudicated by a radiologist for category, anatomic region, and criticality, presents each reference in structured and prose form with identical content, and adds radiologist-certified equivalent pairs whose correct error count is zero. (2) We test whether existing metrics agree with adjudicated errors, whether that agreement holds for critical errors and across reference formats, and whether it holds on ReXVal\cite{yu2023} (Fig.~\ref{fig:concept}b). (3) We train CERA-4B, a simple fine-tuned model, as a reference baseline showing that these properties are attainable (Fig.~\ref{fig:concept}c), and release it with the benchmark.

\section{Results}\label{sec:results}

\subsection{CERA-Bench reference standard}

CERA-Bench pairs 50 reference reports from the CT-RATE validation split\cite{ctrate} with 200 candidate reports that carry injected errors, and each pair is scored against a structured and a prose form of its reference, for 400 scored rows (Methods). Every error was labeled by category, anatomic region, and criticality, where a critical error is one that could plausibly change management, and a second radiologist adjudicated all disagreements between the first-pass labels of a radiologist (R1) and an LLM annotator. The adjudicated standard contains 489 errors in 156 of the 200 pairs, of which 243 are critical and 246 minor (Supplementary Table~3). Cohen $\kappa$ between R1 and the LLM annotator was high for error category at 0.873 and limited for criticality at 0.377. A separate set of 100 equivalent pairs, in which the candidate is the reference in its other form, has a correct error count of zero.

\subsection{Agreement with adjudicated error counts}

We scored 16 existing metrics on all 400 rows and measured their agreement with the adjudicated error count by the Kendall $\tau$-b coefficient, with its sign set so that a higher value means closer agreement with the adjudicated count (Table~\ref{tab:agreement}). The two first-pass label sets, scored against the adjudicated standard to which they contributed, give a reference point for attainable agreement.

\begin{table}[!t]
\caption{Agreement with the adjudicated error count on CERA-Bench}
\label{tab:agreement}
\footnotesize\setlength{\tabcolsep}{3pt}
\begin{tabular*}{\textwidth}{@{\extracolsep{\fill}}lccccc@{}}
\toprule
Method & $\tau$, total & 95\% CI & $\tau$, critical & $\tau$, minor & Margin \\
\midrule
\addlinespace[3pt]
\multicolumn{6}{@{}l}{\textit{First-pass label sets}} \\
\addlinespace[3pt]
\quad Radiologist R1 & 0.857 & 0.81--0.90 & 0.515 & 0.664 & $-$0.149 \\
\quad LLM annotator & 0.828 & 0.77--0.89 & 0.613 & 0.549 & +0.065 \\
\addlinespace[3pt]
\midrule
\addlinespace[3pt]
\multicolumn{6}{@{}l}{\textit{Lexical overlap}} \\
\addlinespace[3pt]
\quad BLEU & 0.334 & 0.27--0.40 & 0.227 & 0.309 & $-$0.082 \\
\quad ROUGE-L & 0.219 & 0.16--0.27 & 0.117 & 0.240 & $-$0.123 \\
\addlinespace[3pt]
\midrule
\addlinespace[3pt]
\multicolumn{6}{@{}l}{\textit{Embedding similarity}} \\
\addlinespace[3pt]
\quad BERTScore & 0.294 & 0.25--0.34 & 0.192 & 0.286 & $-$0.094 \\
\quad RadEvalBERTScore & 0.120 & 0.06--0.18 & 0.140 & 0.073 & +0.067 \\
\addlinespace[3pt]
\midrule
\addlinespace[3pt]
\multicolumn{6}{@{}l}{\textit{Clinical entity and label extraction}} \\
\addlinespace[3pt]
\quad RadGraph & 0.236 & 0.16--0.31 & 0.196 & 0.204 & $-$0.008 \\
\quad RaTEScore & 0.224 & 0.16--0.29 & 0.154 & 0.223 & $-$0.070 \\
\quad RadGraph F1 & 0.205 & 0.13--0.29 & 0.173 & 0.177 & $-$0.004 \\
\quad F1CheXbert & 0.153 & 0.05--0.26 & 0.059 & 0.171 & $-$0.112 \\
\quad F1RadBERT-CT & 0.147 & 0.06--0.23 & 0.177 & 0.108 & +0.070 \\
\quad SRR-BERT & 0.122 & 0.04--0.21 & 0.177 & 0.062 & +0.115 \\
\quad Temporal F1 & 0.096 & 0.02--0.16 & 0.066 & 0.103 & $-$0.037 \\
\addlinespace[3pt]
\midrule
\addlinespace[3pt]
\multicolumn{6}{@{}l}{\textit{Composite}} \\
\addlinespace[3pt]
\quad RadCliQ-v1 & 0.284 & 0.23--0.35 & 0.171 & 0.283 & $-$0.113 \\
\addlinespace[3pt]
\midrule
\addlinespace[3pt]
\multicolumn{6}{@{}l}{\textit{LLM-based}} \\
\addlinespace[3pt]
\quad MedVAL-4B, risk level & 0.584 & 0.53--0.65 & 0.492 & 0.398 & +0.094 \\
\quad MedVAL-4B, error count & 0.498 & 0.44--0.56 & 0.268 & 0.489 & $-$0.221 \\
\quad CRIMSON-GPT typed, predicted count & 0.583 & 0.54--0.64 & 0.308 & 0.540 & $-$0.232 \\
\quad CT-FineBench\textsuperscript{a} & 0.411 & 0.33--0.50 & 0.262 & 0.383 & $-$0.121 \\
\quad CRIMSON, predicted count & 0.135 & 0.04--0.23 & 0.068 & 0.144 & $-$0.075 \\
\quad GREEN & 0.126 & 0.04--0.21 & 0.003 & 0.236 & $-$0.233 \\
\addlinespace[3pt]
\midrule
\addlinespace[3pt]
\textbf{CERA-4B, error count} & 0.778 & 0.72--0.83 & 0.491 & 0.577 & $-$0.086 \\
\textbf{CERA-4B, critical count} & 0.701 & 0.65--0.75 & 0.640 & 0.385 & +0.255 \\
\addlinespace[3pt]
\botrule
\end{tabular*}
\footnotetext{\raggedright Kendall $\tau$-b against the adjudicated error count on the scored rows, with 95\% confidence intervals from a bootstrap that resamples source reports. Margin is $\tau$ (critical) minus $\tau$ (minor). The first-pass label sets of radiologist R1 and the LLM annotator are scored against the adjudicated standard to which they contributed and indicate attainable agreement. CERA-4B is the fine-tuned reference baseline described in Methods; its two rows are two outputs of one model, the number of emitted errors and the number of emitted errors labeled critical. \textsuperscript{a}Evaluated on the 320 rows for which the released question file of CT-FineBench contains items; all other rows use 400. CRIMSON denotes its released checkpoint, and CRIMSON-GPT typed its typed error-extraction prompt run against a commercial model. The aggregate CRIMSON scores are given in Supplementary Table~1. Additional configurations and all paired comparisons are given in Supplementary Tables~1 and 2.}
\end{table}

Agreement was limited for most metrics, including both metrics designed for CT, CT-FineBench\cite{ctfinebench} and F1RadBERT-CT.\cite{radbert} The two strongest existing methods were LLM-based, MedVAL with its risk level and the typed error-extraction prompt of CRIMSON run against a commercial model, and both reached $\tau = 0.58$. The released CRIMSON checkpoint and GREEN\cite{green} were among the weakest, and no metric that works without an LLM exceeded BLEU.

\subsection{Agreement by error criticality}

\begin{figure}[t]
\centering
\includegraphics[width=0.9\linewidth]{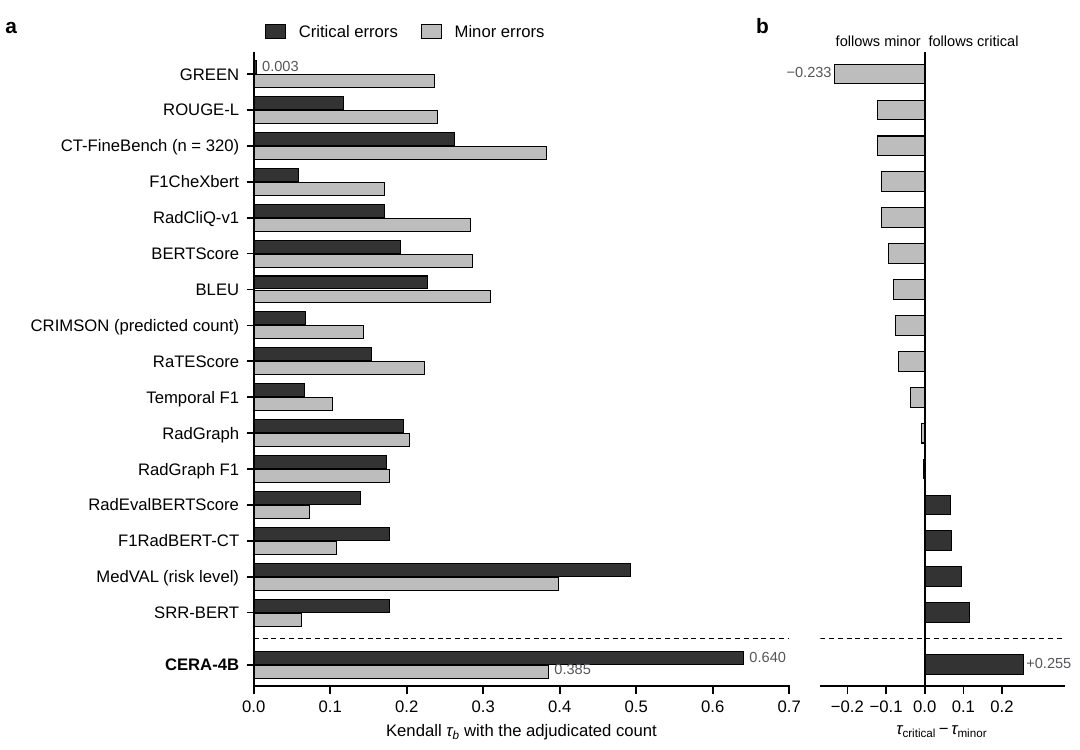}
\caption{\textbf{Agreement with adjudicated critical and minor errors.} \textbf{a}. Kendall $\tau$-b with the adjudicated critical-error and minor-error counts on CERA-Bench for the 16 existing metrics and the reference baseline, sorted by the difference between the two. \textbf{b}. The difference, shaded by the count that the method follows more closely. MedVAL is shown by its risk level, CRIMSON by its released checkpoint, and CERA-4B by its critical count. Values are given in Table~\ref{tab:agreement}.}
\label{fig:criticality}
\end{figure}

Limited overall agreement leaves open which errors a metric follows, and critical errors matter most, so we computed agreement with the critical-error count and the minor-error count separately (Table~\ref{tab:agreement}; Fig.~\ref{fig:criticality}). For 12 of the 16 metrics, agreement was lower for critical errors than for minor errors. The gap was largest for GREEN, whose agreement with the critical-error count was close to zero, and CT-FineBench showed the same direction. MedVAL was the exception among the stronger methods: its risk level agreed more closely with critical errors, and its error count did not. These comparisons correlate each score with two counts that differ in distribution, and criticality was the least reliable annotation field, but they show that agreement with the total count overstates agreement on the errors that would change management.

\subsection{Robustness to reference format}

We next tested whether scores depend on how the reference is written. Each pair was scored against both forms of the same reference, so any difference between the two scores reflects format alone. We report the change in $\tau$ between forms and cross-format consistency, the Spearman correlation between the scores that a metric assigns to the same pairs under the two forms (Table~\ref{tab:structure}).

\begin{table}[!t]
\caption{Robustness to the format of the reference report}
\label{tab:structure}
\footnotesize\setlength{\tabcolsep}{3pt}
\begin{tabular*}{\textwidth}{@{\extracolsep{\fill}}lccccc@{}}
\toprule
Method & $\tau$, structured & $\tau$, prose & $|\Delta\tau|$ & \begin{tabular}[b]{@{}c@{}}Cross-format\\consistency\end{tabular} & Identical \\
\midrule
\addlinespace[3pt]
\multicolumn{6}{@{}l}{\textit{Lexical overlap}} \\
\addlinespace[3pt]
\quad BLEU & 0.407 & 0.269 & 0.138 & 0.782 & 0\% \\
\quad ROUGE-L & 0.400 & 0.085 & 0.314 & 0.389 & 0\% \\
\addlinespace[3pt]
\midrule
\addlinespace[3pt]
\multicolumn{6}{@{}l}{\textit{Embedding similarity}} \\
\addlinespace[3pt]
\quad RadEvalBERTScore & 0.284 & $-$0.038 & 0.322 & 0.566 & 0\% \\
\quad BERTScore & 0.417 & 0.138 & 0.279 & 0.490 & 0\% \\
\addlinespace[3pt]
\midrule
\addlinespace[3pt]
\multicolumn{6}{@{}l}{\textit{Clinical entity and label extraction}} \\
\addlinespace[3pt]
\quad Temporal F1 & 0.094 & 0.098 & 0.004 & 0.996 & 98\% \\
\quad F1RadBERT-CT & 0.166 & 0.127 & 0.040 & 0.936 & 97\% \\
\quad SRR-BERT & 0.144 & 0.102 & 0.042 & 0.899 & 64\% \\
\quad RadGraph F1 & 0.307 & 0.098 & 0.209 & 0.686 & 0\% \\
\quad F1CheXbert & 0.205 & 0.101 & 0.104 & 0.678 & 42\% \\
\quad RaTEScore & 0.372 & 0.121 & 0.251 & 0.651 & 0\% \\
\quad RadGraph & 0.353 & 0.113 & 0.240 & 0.622 & 0\% \\
\addlinespace[3pt]
\midrule
\addlinespace[3pt]
\multicolumn{6}{@{}l}{\textit{Composite}} \\
\addlinespace[3pt]
\quad RadCliQ-v1 & 0.377 & 0.203 & 0.175 & 0.766 & 0\% \\
\addlinespace[3pt]
\midrule
\addlinespace[3pt]
\multicolumn{6}{@{}l}{\textit{LLM-based}} \\
\addlinespace[3pt]
\quad CT-FineBench\textsuperscript{a} & 0.410 & 0.413 & 0.002 & 0.998 & 92\% \\
\quad CRIMSON-GPT typed, predicted count & 0.587 & 0.579 & 0.008 & 0.922 & 36\% \\
\quad MedVAL-4B, risk level & 0.605 & 0.566 & 0.039 & 0.688 & 66\% \\
\quad MedVAL-4B, error count & 0.520 & 0.480 & 0.041 & 0.632 & 38\% \\
\quad GREEN & 0.162 & 0.096 & 0.066 & 0.626 & 18\% \\
\quad CRIMSON, predicted count & 0.237 & 0.027 & 0.211 & 0.519 & 41\% \\
\addlinespace[3pt]
\midrule
\addlinespace[3pt]
\textbf{CERA-4B} & 0.787 & 0.774 & 0.013 & 0.926 & 62\% \\
\addlinespace[3pt]
\botrule
\end{tabular*}
\footnotetext{\raggedright Each of the 200 reference--candidate pairs was scored twice, with the reference presented as a structured template and as free prose with identical clinical content. $\tau$ is Kendall $\tau$-b against the adjudicated error count within each form. Cross-format consistency is the Spearman correlation $\rho$ between the scores that a method assigns to the same pairs under the two forms. Identical is the percentage of pairs scored identically. Rows are sorted by cross-format consistency within each group. \textsuperscript{a}CT-FineBench is evaluated on the 160 pairs that it scores under both forms.}
\end{table}

Twelve of the 16 metrics had cross-format consistency below 0.80, and several also lost rank agreement under the prose form, most markedly ROUGE-L. Rank agreement and per-pair stability could differ: MedVAL kept its agreement with the adjudicated count while its per-pair scores changed. Among the 16 metrics, the four with cross-format consistency near or above 0.90, CT-FineBench, Temporal F1, F1RadBERT-CT, and SRR-BERT, all agreed poorly with the adjudicated standard. Among the additional configurations, the commercial CRIMSON configuration was the only existing method that combined cross-format consistency above 0.90 with agreement above 0.50.

The equivalence set measures the same property against a known answer, because every error reported on a certified-equivalent pair is a false positive (Table~\ref{tab:equivalence}). CRIMSON, GREEN, and MedVAL each reported more than one error per equivalent pair on average, and most of the errors reported by GREEN were omissions, as if the reformatted reference had lost content. For most existing metrics, part of the score assigned to a chest CT report reflected how the reference was written.

\begin{table}[!t]
\caption{Errors reported on radiologist-certified equivalent report pairs}
\label{tab:equivalence}
\footnotesize\setlength{\tabcolsep}{3pt}
\begin{tabular*}{\textwidth}{@{\extracolsep{\fill}}lccc@{}}
\toprule
Method & Mean errors reported & Pairs flagged & Pairs with no error \\
\midrule
CRIMSON, predicted count & 1.840 & 37\% & 63/100 \\
GREEN, error count & 1.670 & 56\% & 44/100 \\
MedVAL-4B & 1.170 & 70\% & 30/100 \\
\midrule
\textbf{CERA-4B} & 0.040 & 1\% & 99/100 \\
\botrule
\end{tabular*}
\footnotetext{\raggedright One hundred pairs in which the candidate is the reference content presented in the other form. Before labeling errors, R1 confirmed that the structured form of each source report matched its original report, so the correct count is zero and any reported error is a false positive. Of the errors reported by GREEN, 1.28 per pair were omissions. Metrics that return a similarity score instead of an error count are not shown.}
\end{table}

\subsection{Agreement across benchmarks and error burden}

\begin{figure}[t]
\centering
\includegraphics[width=\linewidth]{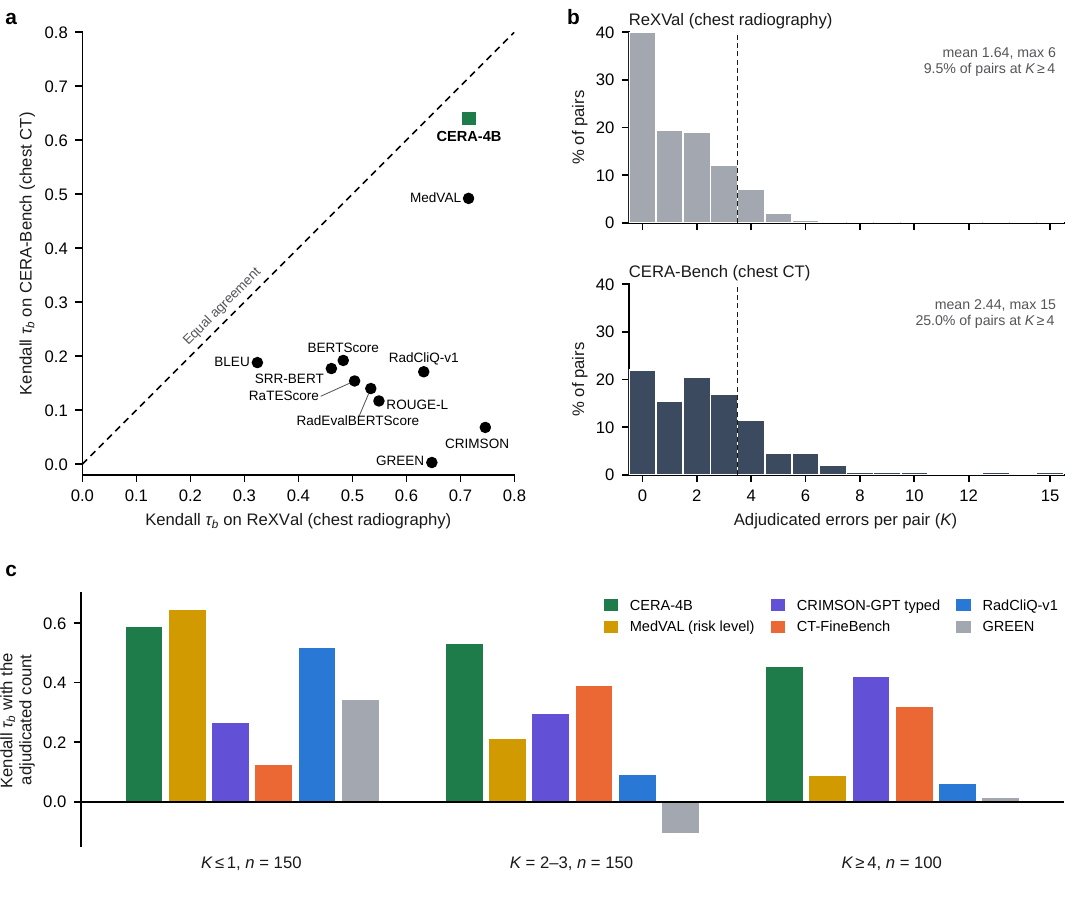}
\caption{\textbf{Agreement across benchmarks and error burden.} \textbf{a}. Kendall $\tau$-b against the clinically significant error count on ReXVal and the critical-error count on CERA-Bench, with the same implementation and output of each method. Points below the dashed line agree less on CERA-Bench. Method outputs and values are as in Table~\ref{tab:transfer}. \textbf{b}. Errors per pair in ReXVal and CERA-Bench. ReXVal means over six radiologists are binned by their integer part, and the dashed line marks four errors. \textbf{c}. Kendall $\tau$-b with the adjudicated error count within strata of that count ($K$) for six representative methods. Methods should be compared within a stratum only.}
\label{fig:transfer}
\end{figure}

Because the candidates of CERA-Bench carry injected errors, we examined how the same metrics perform on ReXVal,\cite{yu2023} a chest radiograph benchmark of 200 report pairs in which six radiologists counted clinically significant errors in existing reports retrieved from the MIMIC-CXR\cite{mimiccxr} training corpus. This analysis tests the findings on real candidate reports and, at the same time, in a second modality. We compared each score with the clinically significant error count on ReXVal and with the critical-error count on CERA-Bench (Table~\ref{tab:transfer}; Fig.~\ref{fig:transfer}). Every method had lower agreement on CERA-Bench, and the decrease was largest for the released CRIMSON checkpoint and for GREEN, whose published scalar score agreed well with radiologists on ReXVal and hardly at all on CERA-Bench. MedVAL, which was trained on a range of medical-text tasks, had the smallest decrease among the LLM-based metrics.

\begin{table}[!t]
\caption{Agreement on a chest radiograph benchmark and on CERA-Bench}
\label{tab:transfer}
\footnotesize\setlength{\tabcolsep}{3pt}
\begin{tabular*}{\textwidth}{@{\extracolsep{\fill}}lcccc@{}}
\toprule
 & \multicolumn{3}{c}{Clinically significant errors} & All errors \\
\cmidrule(lr){2-4}
Method & ReXVal & CERA-Bench & Difference & CERA-Bench \\
\midrule
CRIMSON, predicted count & 0.746 & 0.068 & $-$0.678 & 0.135 \\
MedVAL-4B (risk level) & 0.715 & 0.492 & $-$0.223 & 0.584 \\
GREEN (scalar score) & 0.647 & 0.003 & $-$0.644 & 0.126 \\
RadCliQ-v1 & 0.632 & 0.171 & $-$0.462 & 0.284 \\
ROUGE-L & 0.549 & 0.117 & $-$0.432 & 0.219 \\
RadEvalBERTScore & 0.534 & 0.140 & $-$0.393 & 0.120 \\
RaTEScore & 0.504 & 0.154 & $-$0.350 & 0.224 \\
BERTScore & 0.483 & 0.192 & $-$0.292 & 0.294 \\
SRR-BERT & 0.461 & 0.177 & $-$0.285 & 0.122 \\
BLEU (RadEval) & 0.324 & 0.188 & $-$0.136 & 0.287 \\
\midrule
\textbf{CERA-4B, critical count} & 0.716 & 0.640 & $-$0.076 & 0.701 \\
\botrule
\end{tabular*}
\footnotetext{\raggedright Kendall $\tau$-b against the clinically significant error count of each benchmark: the mean significant-error count over six radiologists on ReXVal (200 pairs) and the adjudicated critical-error count on CERA-Bench (400 rows). The CERA-Bench value against all errors is shown for reference and is not compared with ReXVal. All ReXVal values are our recomputation with RadEval implementations. GREEN enters by its published scalar score; scored by its summed error counts, it reaches $\tau = 0.746$ on ReXVal. CERA-4B, the reference baseline, was trained on chest CT reports only and enters by its count of errors labeled critical on both benchmarks; its total error count reaches $\tau = 0.784$ on ReXVal and 0.491 against the critical-error count on CERA-Bench. BLEU here is the RadEval implementation, which gives lower values on CERA-Bench than the standalone implementation in Table~\ref{tab:agreement}. The two benchmarks differ in imaging modality, candidate construction, and error burden.}
\end{table}

The two benchmarks also differ in error burden: pairs with four or more errors made up 25.0\% of CERA-Bench and 9.5\% of ReXVal (Fig.~\ref{fig:transfer}b). Within CERA-Bench, among pairs with at most one adjudicated error, BLEU, BERTScore, ROUGE-L, and RadCliQ-v1 reached moderate agreement, and among pairs with more errors their agreement was close to zero, as was that of GREEN. The risk level of MedVAL, one of the two strongest existing methods overall, showed the same pattern (Fig.~\ref{fig:transfer}c; Supplementary Table~5). The pattern is consistent with metrics that detect whether a report contains an error but separate poorly among reports that contain several, a distinction that ReXVal, with few such pairs, seldom requires. Stratifying by the error count changes its distribution and ties, so these values compare methods within a stratum and do not measure a decline across strata. Because the benchmarks also differ in modality, report length, and candidate construction, error burden is a plausible but unproven contributor to the difference between them.

\subsection{Performance of the reference baseline}

Limited agreement across existing metrics could mean that higher agreement is out of reach on this benchmark. To test that, we trained CERA-4B, a low-rank adaptation of an open-weight 4.27-billion-parameter language model, on report pairs built from the CT-RATE training split. For each pair, CERA-4B emits a list of errors, each with a category, an anatomic region, verbatim evidence quotes, an explanation, and a critical or minor label. We evaluated it with the code used for every other method.

The error count of CERA-4B reached $\tau = 0.778$ (95\% CI, 0.72--0.83), the highest of any evaluated method, and all 13 paired comparisons in the tested family were significant after Holm correction (Supplementary Table~2), as was a separate comparison with the commercial CRIMSON configuration. Its rank agreement was stable across reference forms, and it reported almost no errors on certified-equivalent pairs (Tables~\ref{tab:structure} and \ref{tab:equivalence}). The count of errors that it labeled critical agreed more closely with the adjudicated critical-error count than the MedVAL risk level did ($\Delta\tau = +0.147$; $p = 0.003$; an exploratory comparison outside the corrected family), separated pairs with and without a critical error with an area under the receiver operating characteristic curve of 0.839, and gave the largest margin between critical and minor agreement of any evaluated method (Table~\ref{tab:agreement}). That margin rests on a criticality label with limited annotator agreement and should be interpreted with caution. On ReXVal, where it was applied without any training on chest radiographs, its agreement with the counts of six radiologists remained high (Table~\ref{tab:transfer}; Supplementary Table~7).

The baseline ranked reports better than it counted their errors. CERA-4B overcounted by a mean of 0.78 errors per pair, with a bias that grew with error burden (Supplementary Table~4). In error-level matching by category, which does not require matched errors to concern the same finding and therefore gives an upper bound, its emitted errors matched adjudicated errors with moderate precision and higher recall (Supplementary Table~10). Almost all of its evidence quotes occurred verbatim in the cited report, which establishes that the quotations are faithful and leaves the correctness of each asserted error unverified (Supplementary Table~6; an example is shown in Supplementary Fig.~1). A model of modest size can therefore attain the agreement, severity sensitivity of its critical-error output, and cross-format rank stability that the benchmark tests, while its absolute counts require calibration.

\section{Discussion}\label{sec:discussion}

Report generators for chest CT are compared with automated metrics, most of which were validated on chest radiograph reports. Such metrics should give worse scores to reports with more clinical errors, follow critical errors at least as closely as minor ones, and be robust to reporting style. On CERA-Bench, most of the 16 existing metrics showed limited agreement with adjudicated errors, agreed less closely on critical than on minor errors, and changed their scores when only the reference format changed, with several reporting errors on pairs with identical content. A simple fine-tuned baseline showed all three properties on this benchmark, and its agreement on ReXVal indicates that what it learned extends beyond its training labels.

These findings extend the evaluation approach that Yu et al.\cite{yu2023} established for chest radiographs, in which metrics are judged by their agreement with radiologist error counts. The metrics agreed more closely on ReXVal than on CERA-Bench, so validation on chest radiographs does not ensure agreement on chest CT. Compared with CTest-Metric\cite{ctestmetric} and CT-FineBench,\cite{ctfinebench} CERA-Bench adds per-error annotation with criticality, a format change applied to the reference with content held fixed, and equivalent pairs on which a metric should report no error. This difference in level of detail may explain why CTest-Metric found GREEN\cite{green} to be its best-correlating metric: a score can respond to the presence of an error, which an overall rating rewards, without separating reports that contain different numbers of errors. The standards also differ on normal statements, which GREEN counts as findings\cite{crimson} and our standard does not.

Agreement with a total error count does not show which errors a metric follows. For example, a generator that omits a lung mass and one that omits a note on degenerative spine change both make one omission, and a metric that follows the total ranks them alike. Because minor errors can dominate a pooled value, agreement should be reported separately for critical errors.

Sensitivity to reference format penalizes writing style rather than clinical error, and it can change how generators are ranked.\cite{gallifant2024} It cannot be detected on the outputs of current chest CT generators, which largely reproduce the prose style of CT-RATE, or on ReXVal, whose reports are all free text from one institution.\cite{yu2023,mimiccxr} Testing it requires a controlled change of the reference format and equivalent pairs, on which any reported error is a false positive. Rank agreement can also hold while per-pair scores change, as it did for MedVAL,\cite{medval} so a metric should be checked for stable scores and not only for stable agreement. Reports are written in many styles across institutions and generators, so a score that holds only for one reference style does not carry over to another.

This study has several main limitations. First, the candidates carry injected errors. Metrics and the reference standard compare texts without the image, so an injected error is the same kind of discrepancy as a generator error, but the distribution and phrasing of errors in deployed generators may differ; the ReXVal analysis, on existing reports, partly addresses this. Second, the benchmark is small, because labeling every error in a chest CT report is slow, and it comes from one public cohort, so generalizability to other institutions is untested. Third, an LLM was one of the two first-pass annotators and the labels on which both annotators agreed were not re-read, so an error that both annotators shared would go undetected.\cite{balasubramanian2025} Finally, criticality was the least reliable annotation field, its threshold may differ between radiologists, and the critical and minor counts differ in distribution, so severity-stratified results indicate the direction of an effect but not its magnitude. The study evaluates metrics and provides no evidence for certifying a generator for clinical use.

In practice, a researcher evaluating a chest CT report generator should report agreement with critical errors alongside overall agreement, check that the metric is robust to reference format, and validate it in the setting where it will be used,\cite{chao2026} because otherwise a gain on the metric can reflect minor errors or the style of the reference rather than fewer critical errors. Future metrics should weight errors by their clinical consequence and be robust to reporting style. CERA-Bench provides a test of both in chest CT report evaluation, with CERA-4B as a reference baseline for further development.

\section{Methods}\label{sec:methods}

\subsection{Study design and data sources}

This retrospective study used only de-identified, publicly available data, and each dataset was used in accordance with its data-use agreement. No data from the authors' institutions were used, so institutional ethical approval and informed consent were not required. All analyses used report text only. Chest CT reports were the findings sections of CT-RATE,\cite{ctrate} a single-center dataset of examinations performed between May 2015 and January 2023. Chest radiograph report pairs came from ReXVal,\cite{yu2023} which derives from MIMIC-CXR.\cite{mimiccxr}

\subsection{Source reports and reference forms}

\begin{figure}[!t]
\centering
\includegraphics[width=\linewidth]{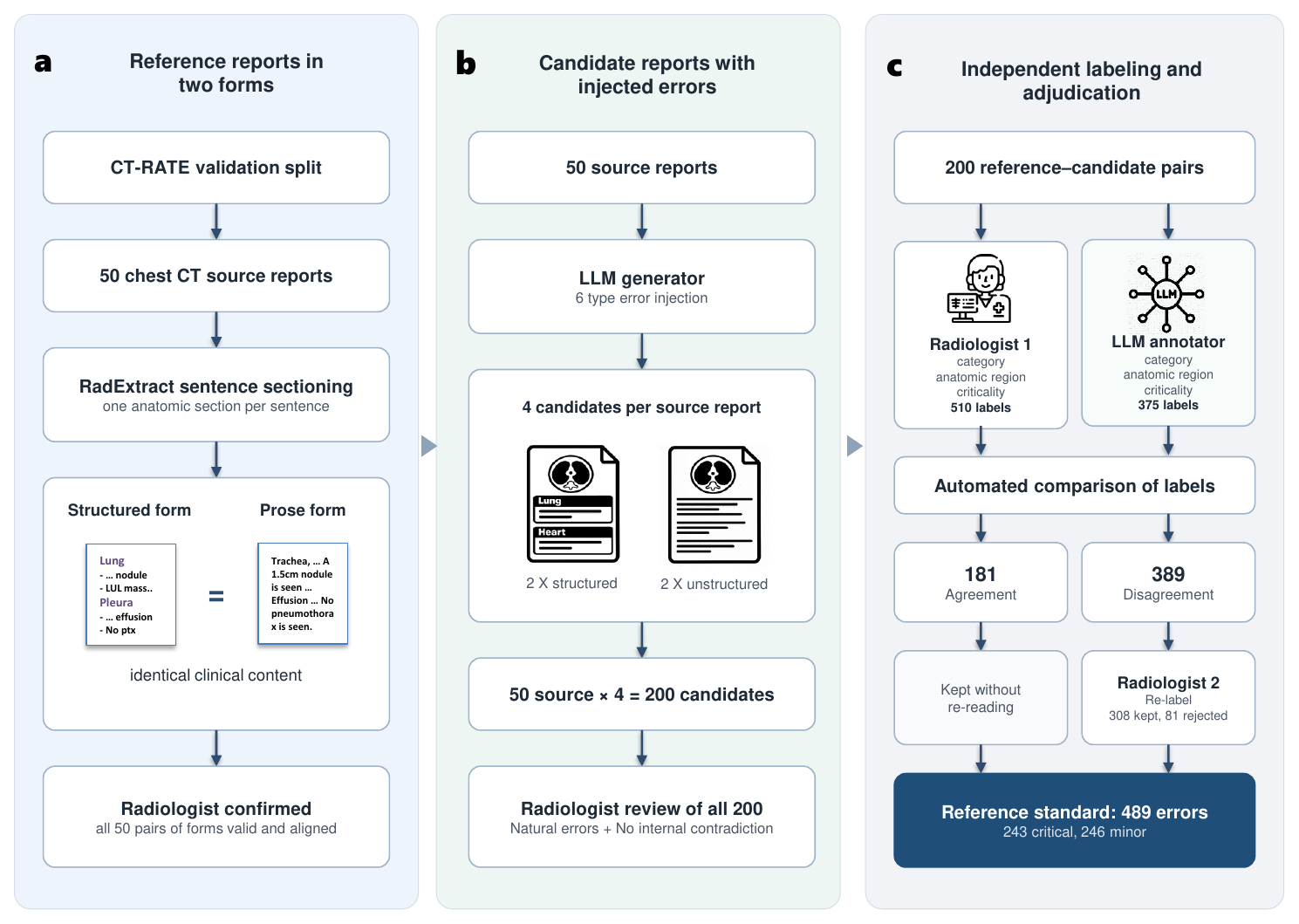}
\caption{\textbf{Construction of CERA-Bench.} \textbf{a}. Fifty CT-RATE validation reports (source reports) were split into anatomic sections and presented in a structured and a prose form with identical content, which radiologist 1 confirmed. \textbf{b}. An LLM generator wrote four candidates per source report, two structured and two unstructured, with injected errors, and a radiologist reviewed all 200. \textbf{c}. Radiologist 1 and an LLM annotator labeled all pairs independently. The 181 items on which the two label sets agreed were retained, and radiologist 2, blinded to the source of each label, adjudicated the 389 items on which they disagreed, giving 489 errors.}
\label{fig:overview}
\end{figure}

Fifty reports sampled from the unique report texts of the CT-RATE validation split served as source reports, so no two are the same report. Each source report was presented in two forms (Fig.~\ref{fig:overview}a) from a per-sentence anatomic section assignment produced with RadExtract,\cite{radextract} a version of the LangExtract library for radiology reports that structures a report with a Gemini model, here Gemini 3 Flash, and links each extracted item to its source text. The structured form groups sentences under bracketed section headers in a fixed order with one bullet per sentence, and the prose form concatenates the same sentences as running text. Both forms are produced from that assignment by deterministic template code, so a language model contributes to the sectioning step and none is invoked when the forms are produced. As the first annotation step, Radiologist 1 (R1) reviewed the structured form of every source report against the original text and confirmed that it introduced no clinical contradiction and placed each sentence in the correct section; R1 labeled errors only after this confirmation. The two forms therefore carry the same clinical content.

\subsection{Candidate construction}

For each source report, one call to an LLM (Gemini 3.1 Pro with a high thinking budget; the versions and settings of all models and software are listed in Supplementary Table~12) generated four candidate reports (Fig.~\ref{fig:overview}b). The prompt instructed the model to act as a thoracic radiologist and editor, to preserve the clinical content of the source report except for intentionally injected errors drawn from a closed list of six error types, and to inject zero to seven errors per candidate. Two candidates per source report (V1 and V2) are structured reports with anatomic section headings, and two (V3 and V4) are unstructured narrative prose. The output was validated against a schema that required exactly four uniquely identified candidates. The prompt requests no error annotations from the generator, and all reported counts derive from the reference standard described below. A radiologist reviewed all 200 candidates and confirmed that each injected error read as a natural reporting error and that none contradicted another statement in the same report. Each candidate was scored against both forms of its reference, with the candidate text unchanged. The benchmark therefore consists of 50 source reports, 200 unique reference--candidate pairs, and 400 scored rows.

\subsection{Reference-standard annotation and adjudication}

Annotation followed a design of two independent first-pass label sets with adjudication of disputed items (Fig.~\ref{fig:overview}c).\cite{ciatto2005} Radiologist 1 (R1; board-certified thoracic radiologist with 15 years of experience) labeled every clinically distinct error of the candidate relative to the source report in all 200 pairs, assigning a category, an anatomic region, and a criticality to each (510 labels before adjudication). An LLM annotator (Claude Opus 5) labeled the same 200 pairs independently. Its prompt supplies only the reference and the candidate report, without the labels of R1, and fixes the decision rules: omission of a negative or normal statement is not an error, assertion of a negative that contradicts a positive reference finding is an error, and paraphrase, reordering, section reformatting, and equivalent synonyms or units are not errors. The LLM annotator supported each error that it listed with verbatim quotations from the reports (375 labels).

An automated comparison of the two label sets identified 181 items with identical labels and 389 disputed items: 195 proposed by R1 only, 134 proposed by both with differing attributes, and 60 proposed by the LLM annotator only. The LLM annotator listed 70 errors without a matching R1 label; R2 found that 10 of them described a finding that R1 had labeled with different wording and merged each with that item, leaving 60. Radiologist 2 (R2; board-certified thoracic radiologist with 4 years of experience, at a different hospital from R1), blinded to the source of each proposal, adjudicated all 389 disputed items in a purpose-built review tool. R2 retained 308 items as errors and rejected 81; among the 134 attribute disputes, R2 adopted the label of the LLM annotator for 115 and that of R1 for 19. The reference standard is the union of the 181 agreed items and the 308 retained items, for 489 errors. The agreed items were not re-read. We therefore describe the standard as adjudicated on all disagreements.

\paragraph{Error taxonomy, anatomic regions, and criticality}
Each error received three labels. The first is one of five categories: (1) false finding, in which the candidate asserts a finding not supported by the reference; (2) omission, in which the candidate does not mention a positive finding present in the reference; (3) location, in which a correct finding has the wrong laterality, lobe, segment, or position; (4) severity, in which a correct finding has the wrong size, extent, grade, or multiplicity; and (5) comparison, in which an interval-change statement is wrong, spurious, or omitted. The omission of a negative or normal statement was not counted as an error. All analyses use these five categories. In the released file, 34 of the 48 comparison errors also carry a finer label, 17 spurious and 17 omitted, which maps them onto the six error types of ReXVal.\cite{yu2023} The second label is one of nine anatomic regions: lungs and airways, cardiovascular, mediastinum and hila, pleura, upper abdomen, bones and spine, chest wall, lower neck, and others. The third label is criticality, either critical or minor. The annotation instructions define a critical error as one that ``could plausibly change diagnosis, management, treatment, urgency, follow-up, or patient safety'' and a minor error as one that ``is real but would not materially affect clinical decisions,'' and they direct the annotator to judge the consequence of the specific error and to choose minor when uncertain. Both radiologists worked from this definition.

\paragraph{Reliability}
Agreement between R1 and the LLM annotator was computed with the Cohen $\kappa$ coefficient\cite{cohen1960} on the 315 items labeled by both, comprising the 181 agreed items and the 134 items with differing attributes. Restricting the calculation to the 134 disputed items would condition on disagreement, so that restriction was not used.

\paragraph{Equivalence set}
A separate set of 100 pairs tests false positives on rewording. In each pair the candidate is the reference content presented in the other form, with 50 pairs in each direction so that neither form is treated as the original. A radiologist verified that none of the 100 pairs contained an error.

\subsection{Existing metrics}

All methods were evaluated with the same code. Thirteen metrics were computed locally from public code or weights, BLEU\cite{bleu} with a standalone implementation and the others with RadEval:\cite{radeval} ROUGE-L,\cite{rouge} BERTScore,\cite{bertscore} RadEvalBERTScore,\cite{radeval} RadGraph in two variants,\cite{radgraph} RadCliQ-v1,\cite{yu2023} RaTEScore,\cite{ratescore} SRR-BERT,\cite{srrbert} F1CheXbert,\cite{chexbert} F1RadBERT-CT,\cite{radbert} Temporal F1,\cite{radeval} and GREEN.\cite{green} The remaining three metrics required separate handling. Several metrics have more than one output or configuration; where we count metrics, MedVAL is represented by its risk level and CRIMSON by its released checkpoint, and the other outputs are reported separately.

CRIMSON\cite{crimson} was run from the released open-weight judge checkpoint of its authors, a fine-tuned MedGemma model,\cite{medgemma} and is represented by its predicted error count, because its aggregate score rose rather than fell with the number of adjudicated errors (Supplementary Table~1). Its typed error-extraction prompt was also run against commercial models and is labeled CRIMSON-GPT (Supplementary Note~3).

MedVAL-4B,\cite{medval} a medical-text validator of 4 billion parameters that emits an error list and a risk level from 1 to 4, was applied without further training. Its released instruction expects the candidate to be a terse impression, which would excuse omissions, so we wrote a report-to-report instruction, and both its risk level and its error count were scored (Supplementary Note~2 and Supplementary Table~11).

CT-FineBench\cite{ctfinebench} was reimplemented with the released question--answer file and the published scoring rules of its authors, and the closed model that they used for answer extraction and comparison was replaced with an open-weight model, Qwen3.5-4B,\cite{qwen35} decoded greedily (Supplementary Note~3). The released file contains no questions for 10 of the 50 source reports, so CT-FineBench scores 320 of the 400 rows, and every comparison with it uses those rows.

The two first-pass label sets are reported as a reference point for attainable agreement and are not treated as metrics.

\subsection{Reference baseline}

\paragraph{Training corpus}
The training corpus was built from CT-RATE training-split reports, with candidate reports generated by ChatGPT-Lunar. Each training example presents a reference and a candidate report and has as its target a list of errors in JSON, each with a category, an anatomic region, a target concept, verbatim evidence quotes where available, an explanation, and a criticality label. The corpus contains 25,051 training examples carrying 188,232 errors. The 5,008 examples without errors were retained so that the model learns to return an empty list.

The criticality labels of the training errors were assigned by an LLM (gpt-5.6-luna) against a rubric anchored to the ReXVal definition of a clinically significant error.\cite{yu2023} No radiologist assigned these labels. The labeler was checked at the level of the report pair: applied to errors predicted on the 400 benchmark rows, its critical-error counts per pair agreed with the adjudicated critical-error counts at $\tau = 0.61$. The labeler called 41\% of false findings critical, against 80\% in the adjudicated standard.

\paragraph{Leakage control}
CT-RATE repeats report text across its training and validation splits. We enumerated exact duplicates and found 45 report texts present in both splits, 3 of which matched benchmark source reports. These duplicates were removed before training. The 50 benchmark source reports were excluded from training and from model selection, the training script enforces the exclusion, and a development set of 212 source reports was used to monitor training.

\paragraph{Model, training, and inference}
CERA-4B is a low-rank adaptation\cite{lora} of Qwen3.5-4B\cite{qwen35} (4.27 billion parameters) with rank 32, scaling factor 64, and dropout 0.05, applied to the attention and feed-forward projections. Training minimized the causal language-modeling loss on the completion tokens only, with a maximum sequence length of 2,048 tokens, a learning rate of $1\times10^{-4}$, and an effective batch size of 96 sequences on four GPUs for two epochs (522 steps; seed 0). Twenty-seven percent of training examples exceeded the maximum length and were truncated. Inference used greedy decoding with a maximum of 4,096 new tokens at batch size 4 in bf16 precision on one NVIDIA RTX A6000, with the adapter merged into the base weights. Output was parsed as JSON, and no output on the 400 benchmark rows failed to parse or was truncated. The score of CERA-4B is the number of emitted errors, and its criticality score is the number of emitted errors labeled critical.

\subsection{Evaluation endpoints}

The primary endpoint was agreement between each method and the adjudicated total error count on all 400 rows, measured by the Kendall $\tau$-b coefficient,\cite{kendall1945} which accommodates the many ties in a count outcome. Secondary endpoints were $\tau$ against the critical-error count and against the minor-error count, their difference (the criticality margin), and the area under the receiver operating characteristic curve for the presence of at least one critical error. Similarity metrics score better reports higher and error counts score worse reports higher, so the sign of each method's score was set once on the full benchmark and every reported $\tau$ expresses agreement with the adjudicated standard: $\tau = 1$ means the same ranking as the adjudicated count and $\tau = 0$ indicates no net rank association. Kendall $\tau$ compares rankings over every two rows, so it applies to any score and does not require a method to output an error count.

Robustness to reference format was measured in three ways: the absolute change in $\tau$ between the structured and prose forms; cross-format consistency, defined as the Spearman correlation between the scores that a method assigns to the same 200 pairs under the two forms, with the percentage of pairs scored identically; and the number of errors reported on the equivalence set, where the correct count is zero.

For methods that emit an error count, absolute agreement with the adjudicated count was summarized by the Bland--Altman bias and 95\% limits of agreement\cite{blandaltman} and by the two-way random-effects, absolute-agreement, single-measurement intraclass correlation coefficient.\cite{shroutfleiss} Error-level detection was scored by multiset matching of emitted and adjudicated errors within each pair on category, micro-averaged to precision, recall, and F1. A match does not require that the two errors concern the same finding. Output-quality measures of CERA-4B are defined in Supplementary Table~6.

Cross-benchmark agreement was assessed on the 200 pairs of ReXVal\cite{yu2023} against the mean count of clinically significant errors over six radiologists, and compared with agreement against the critical-error count on CERA-Bench. Each method entered both benchmarks by the same output, and CERA-4B entered by its critical count. ReXVal was used as released on PhysioNet, and all ReXVal values are our recomputation with the implementations listed above. Agreement was also stratified by adjudicated error count (at most one, two or three, and four or more errors).

Two supplementary analyses extended these endpoints: error-level detection on ReXVal (Supplementary Table~8) and reference-format robustness on chest radiographs, tested on the 40 ReXVal studies with structured findings in the SRRG release\cite{srrbert} (Supplementary Table~9 and Supplementary Note~1).

\subsection{Statistical analysis}

The 400 rows are four candidates under two reference forms for each of 50 source reports and are not independent. All confidence intervals were therefore obtained by a bootstrap that resamples source reports with replacement and carries all rows of a sampled source report together, with 95\% intervals taken as the 2.5th and 97.5th percentiles. Differences in $\tau$ between CERA-4B and each comparator were estimated by a paired version of the same bootstrap, in which both methods are evaluated on the same resampled source reports. Two-sided $p$ values were computed from the ratio of the mean bootstrap difference to its standard error under a normal approximation, which the low skewness of the bootstrap distributions supported (absolute skewness at most 0.16). Confidence intervals for agreement used 1,000 resamples, and paired differences, per-category intervals on CERA-Bench, and the reference-format contrasts used 4,000; analyses on ReXVal resample studies rather than source reports. The Bland--Altman limits of agreement and the intraclass correlation coefficient in Supplementary Table~4 are closed-form and involve no resampling. The $p$ values were adjusted by the Holm--Bonferroni procedure\cite{holm1979} across a family of 13 comparisons: 12 metrics after reduction of redundant sub-metrics to one representative per metric family and CT-FineBench, with MedVAL entered at its risk-level endpoint. The family was assembled by these rules during the analysis and was not preregistered. An adjusted $p < 0.05$ was considered significant. Analyses used Python with SciPy and NumPy (Supplementary Table~12).

\subsection{Use of large language models in study conduct and writing}

Apart from the models that are components of the study (Supplementary Table~12), LLM-based assistants (Claude Code, Anthropic; Codex, OpenAI) were used in three supporting roles: to write the code of the review tool in which R2 adjudicated the disputed items, to check that the reported analyses were consistent with the stored per-pair outputs, and to revise the manuscript text. The assistants did not label, adjudicate, or select data. The authors reviewed and verified all code, analyses, and text and take full responsibility for the content of the manuscript.

\section*{Data availability}
CERA-Bench is available at \url{https://huggingface.co/datasets/lukeingawesome/CERA-Bench} under the CC BY-NC-SA 4.0 license of CT-RATE, with access granted automatically once the user accepts the CT-RATE terms. It contains the report pairs with both reference forms, the final adjudicated reference standard, and the equivalence set. CT-RATE,\cite{ctrate} ReXVal,\cite{yu2023} and MIMIC-CXR\cite{mimiccxr} are available from their maintainers under their own terms.

\section*{Code availability}
The CERA-4B adapter weights (version 1.0.0) and inference code are available for research use at \url{https://huggingface.co/lukeingawesome/CERA-4B} under the CC BY-NC-SA license. Code for model training and statistical analysis, with the prompts used for candidate generation, LLM annotation, and CERA-4B, is available at \url{https://github.com/lukeingawesome/CERA}.

\section*{Acknowledgements}
This research was supported by a grant from the Korea Health Technology R\&D Project through the Korea Health Industry Development Institute (KHIDI), funded by the Ministry of Health and Welfare, Republic of Korea (Grant No. RS-2025-02213531); by the National Research Foundation of Korea (NRF) grant funded by the Ministry of Science and ICT (MSIT) (Grant No. RS-2024-00354666); and by the Institute of Information \& Communications Technology Planning \& Evaluation (IITP) grant funded by the Korea government (MSIT) (Grant No. RS-2025-25442867). The funders had no role in the study design, data collection, analysis or interpretation of data, or writing of this manuscript.

\section*{Author contributions}
H.K. conceived the study, designed and performed the experiments, analyzed the data, prepared the released benchmark and model, and wrote the manuscript. R.Y. performed the first-pass radiologist annotation (R1). J.Y.L. adjudicated the disputed labels (R2). D.L. supervised the engineering aspects of the study. C.M.P. supervised the clinical aspects of the study. All authors read and approved the final manuscript.

\section*{Competing interests}
The authors declare no financial or non-financial competing interests.

\bibliography{references}

\end{document}


\begin{center}
{\Large\bfseries Supplementary Information\par}
\vspace{1em}{\large\PaperTitle\par}
\vspace{1em}\PaperAuthors
\end{center}

\textbf{Contents.} Supplementary Tables 1--12, Supplementary Notes 1--3, and Supplementary Figure 1.

\section*{Supplementary Tables}

\clearpage\textbf{Supplementary Table 1. Agreement with the adjudicated error count on CERA-Bench}

{\singlespacing\footnotesize
\setlength{\tabcolsep}{4pt}
\begin{tabular*}{\textwidth}{@{\extracolsep{\fill}}lcccccc@{}}
\toprule
Method & \textit{n} & $\tau$ (total) & 95\% CI & $\tau$ (critical) & $\tau$ (minor) & Margin \\
\midrule
\textit{Radiologist R1} & 400 & \textit{0.857} & \textit{0.814, 0.901} & \textit{0.515} & \textit{0.664} & \textit{$-$0.149} \\
\textit{LLM annotator} & 400 & \textit{0.828} & \textit{0.770, 0.888} & \textit{0.613} & \textit{0.549} & \textit{+0.065} \\
\midrule
MedVAL-4B, risk level & 400 & 0.584 & 0.527, 0.645 & 0.492 & 0.398 & +0.094 \\
CRIMSON-GPT typed, predicted count & 400 & 0.583 & 0.535, 0.642 & 0.308 & 0.540 & $-$0.232 \\
CRIMSON-GPT typed, missing findings & 400 & 0.572 & 0.505, 0.629 & 0.302 & 0.565 & $-$0.263 \\
MedVAL-4B, error count & 400 & 0.498 & 0.436, 0.562 & 0.268 & 0.489 & $-$0.221 \\
CT-FineBench & 320 & 0.411 & 0.325, 0.496 & 0.262 & 0.383 & $-$0.121 \\
BLEU & 400 & 0.334 & 0.274, 0.395 & 0.227 & 0.309 & $-$0.082 \\
BERTScore & 400 & 0.294 & 0.247, 0.343 & 0.192 & 0.286 & $-$0.094 \\
RadCliQ-v1 & 400 & 0.284 & 0.225, 0.347 & 0.171 & 0.283 & $-$0.113 \\
RadGraph & 400 & 0.236 & 0.164, 0.306 & 0.196 & 0.204 & $-$0.008 \\
RaTEScore & 400 & 0.224 & 0.161, 0.286 & 0.154 & 0.223 & $-$0.070 \\
ROUGE-L & 400 & 0.219 & 0.163, 0.274 & 0.117 & 0.240 & $-$0.123 \\
RadGraph F1 & 400 & 0.205 & 0.128, 0.285 & 0.173 & 0.177 & $-$0.004 \\
F1CheXbert & 400 & 0.153 & 0.052, 0.259 & 0.059 & 0.171 & $-$0.112 \\
F1RadBERT-CT & 400 & 0.147 & 0.058, 0.232 & 0.177 & 0.108 & +0.070 \\
CRIMSON, predicted count & 400 & 0.135 & 0.041, 0.231 & 0.068 & 0.144 & $-$0.075 \\
GREEN & 400 & 0.126 & 0.043, 0.207 & 0.003 & 0.236 & $-$0.233 \\
SRR-BERT & 400 & 0.122 & 0.044, 0.207 & 0.177 & 0.062 & +0.115 \\
RadEvalBERTScore & 400 & 0.120 & 0.060, 0.184 & 0.140 & 0.073 & +0.067 \\
Temporal F1 & 400 & 0.096 & 0.019, 0.162 & 0.066 & 0.103 & $-$0.037 \\
CRIMSON aggregate score (released) & 400 & $-$0.141 & $-$0.226, $-$0.053 & $-$0.153 & $-$0.105 & $-$0.047 \\
CRIMSON-GPT-mini aggregate (untyped) & 400 & $-$0.399 & $-$0.529, $-$0.258 & $-$0.370 & $-$0.270 & $-$0.101 \\
CRIMSON-GPT aggregate (untyped) & 400 & $-$0.462 & $-$0.538, $-$0.390 & $-$0.506 & $-$0.213 & $-$0.293 \\
\midrule
\textbf{CERA-4B, error count} & 400 & 0.778 & 0.721, 0.834 & 0.491 & 0.577 & $-$0.086 \\
\textbf{CERA-4B, critical count} & 400 & 0.701 & 0.650, 0.752 & 0.640 & 0.385 & +0.255 \\
\bottomrule
\end{tabular*}
\par}

Kendall $\tau$-b against the adjudicated count with bootstrap blocked by source report 95\% CIs; margin is $\tau$ (critical) $-$ $\tau$ (minor). Italicized rows are the first-pass label sets of R1 and the LLM annotator, scored against the adjudicated standard to which they contributed, and indicate attainable agreement. CT-FineBench scores the 320 rows for which its question-answer protocol yields answerable questions. This is the full list; Table 1 of the main text omits the CRIMSON aggregate scores, the missing-findings count of CRIMSON-GPT, and the CRIMSON-GPT-mini configuration. Similarity and quality scores were reversed in sign, so a negative $\tau$ means that the score rose with the adjudicated error count. This was the case for the aggregate score of the released CRIMSON checkpoint and of the untyped CRIMSON-GPT runs. The aggregate score of the released checkpoint was also positively correlated with the error count that the same checkpoint emitted ($\tau = +0.27$), so on chest CT reports it did not behave as a quality score. The typed CRIMSON-GPT runs report error counts only; no CRIMSON aggregate score is computed from them.

\clearpage\textbf{Supplementary Table 2. Paired superiority of CERA-4B over each comparison}

{\singlespacing\footnotesize
\setlength{\tabcolsep}{4pt}
\begin{tabular*}{\textwidth}{@{\extracolsep{\fill}}lccccc@{}}
\toprule
Comparator & $\Delta\tau$ & 95\% CI & \textit{z} & \textit{P} & \textit{P}\textsubscript{Holm} \\
\midrule
CRIMSON, predicted count & +0.645 & 0.571, 0.721 & 16.84 & $1.2 \times 10^{-63}$ & $1.6 \times 10^{-62}$ \\
RadEvalBERTScore & +0.657 & 0.569, 0.745 & 14.49 & $1.5 \times 10^{-47}$ & $1.8 \times 10^{-46}$ \\
ROUGE-L & +0.561 & 0.477, 0.650 & 12.79 & $1.9 \times 10^{-37}$ & $2.1 \times 10^{-36}$ \\
RaTEScore & +0.555 & 0.464, 0.642 & 12.24 & $1.8 \times 10^{-34}$ & $1.8 \times 10^{-33}$ \\
GREEN & +0.655 & 0.547, 0.761 & 12.16 & $5.2 \times 10^{-34}$ & $4.7 \times 10^{-33}$ \\
SRR-BERT & +0.656 & 0.545, 0.759 & 12.07 & $1.5 \times 10^{-33}$ & $1.2 \times 10^{-32}$ \\
BERTScore & +0.485 & 0.406, 0.563 & 11.87 & $1.7 \times 10^{-32}$ & $1.2 \times 10^{-31}$ \\
RadGraph & +0.542 & 0.451, 0.641 & 10.96 & $5.7 \times 10^{-28}$ & $3.4 \times 10^{-27}$ \\
RadCliQ-v1 & +0.495 & 0.409, 0.584 & 10.89 & $1.3 \times 10^{-27}$ & $6.5 \times 10^{-27}$ \\
BLEU & +0.445 & 0.357, 0.535 & 9.70 & $2.9 \times 10^{-22}$ & $1.2 \times 10^{-21}$ \\
F1CheXbert & +0.627 & 0.492, 0.761 & 9.15 & $5.6 \times 10^{-20}$ & $1.7 \times 10^{-19}$ \\
MedVAL-4B (risk level) & +0.193 & 0.135, 0.258 & 6.14 & $8.2 \times 10^{-10}$ & $1.6 \times 10^{-9}$ \\
CT-FineBench & +0.322 & 0.213, 0.432 & 5.84 & $5.1 \times 10^{-9}$ & $5.1 \times 10^{-9}$ \\
\bottomrule
\end{tabular*}
\par}

Bootstrap blocked by source report, over 4,000 resamples; $\Delta\tau$ is the mean difference over resamples; two-sided P from a normal approximation with the bootstrap standard error (z = mean/SE; \textbar skewness\textbar{} $\leq$ 0.16 across all comparisons); Holm-Bonferroni over the 13 comparisons, corrected as a single family. All rows use n = 400 except CT-FineBench (n = 320). Measured separately, outside the family: versus CRIMSON's strongest configuration (CRIMSON-GPT typed, $\tau$ = 0.583), $\Delta\tau$ = +0.193 (95\% CI: 0.129, 0.255; z = 6.02; P = 1.7 $\times$ 10\textsuperscript{-9}; point difference 0.778 $-$ 0.583 = 0.195).

\clearpage\textbf{Supplementary Table 3. Composition of the CERA-Bench reference standard}

{\singlespacing\footnotesize
\setlength{\tabcolsep}{4pt}
\begin{tabular*}{\textwidth}{@{\extracolsep{\fill}}lccc@{}}
\toprule
Property & Value & Error category & \textit{n} (share) \\
\midrule
Scored rows & 400 & Omission & 217 (44.4\%) \\
Source reports & 50 (CT-RATE validation) & False finding & 153 (31.3\%) \\
Reference forms & 2 (structured, prose) & Comparison & 48 (9.8\%) \\
Adjudicated errors & 489 & Location & 47 (9.6\%) \\
Errors per pair & mean 2.45, median 2 & Severity & 24 (4.9\%) \\
Criticality & 243 critical, 246 minor & & \\
\bottomrule
\end{tabular*}
\par}

Errors are counted once; each is evaluated under both reference forms, giving 978 error-row observations across the 400 scored rows. Annotator agreement on 315 co-labeled items: $\kappa$ = 0.873 for category (91.1\% raw agreement) and $\kappa$ = 0.377 for criticality (68.9\%).

\clearpage\textbf{Supplementary Table 4. Absolute agreement of emitted counts with the adjudicated count}

{\singlespacing\footnotesize
\setlength{\tabcolsep}{4pt}
\begin{tabular*}{\textwidth}{@{\extracolsep{\fill}}lccccc@{}}
\toprule
Method & Bias & 95\% limits of agreement & MAE & ICC(2,1) & Proportional bias \textit{P} \\
\midrule
CRIMSON, predicted count & +1.535 & $-$6.90, +9.97 & 3.265 & 0.133 & $<10^{-5}$ \\
\midrule
\textbf{CERA-4B} & +0.777 & $-$3.12, +4.67 & 1.143 & 0.716 & $<10^{-5}$ \\
\bottomrule
\end{tabular*}
\par}

Bland--Altman bias and limits of agreement, mean absolute error, and
two-way random single-measure intraclass correlation against the
adjudicated count, for the two count-emitting methods. Proportional bias \textit{P} is from a least-squares regression of the
difference on the mean of the two counts, which treats rows as
independent. Both show proportional bias: accuracy is worst on the
reports with the heaviest error burden.

\clearpage\textbf{Supplementary Table 5. Agreement by adjudicated error-count stratum for selected methods}

{\singlespacing\footnotesize
\setlength{\tabcolsep}{4pt}
\begin{tabular*}{\textwidth}{@{\extracolsep{\fill}}lccccc@{}}
\toprule
Method & K $\leq$ 1 & K = 2--3 & K $\geq$ 4 & All & \textit{n} \\
\midrule
CRIMSON-GPT typed, predicted count & 0.266 & 0.294 & 0.418 & 0.583 & 400 \\
MedVAL-4B (risk level) & 0.643 & 0.210 & 0.087 & 0.584 & 400 \\
MedVAL-4B (error count) & 0.436 & 0.053 & 0.169 & 0.498 & 400 \\
CT-FineBench & 0.124 & 0.387 & 0.317 & 0.411 & 320 \\
BLEU & 0.534 & 0.112 & 0.060 & 0.334 & 400 \\
RadCliQ-v1 & 0.517 & 0.091 & 0.060 & 0.284 & 400 \\
BERTScore & 0.484 & 0.095 & 0.059 & 0.294 & 400 \\
RaTEScore & 0.457 & 0.023 & 0.023 & 0.224 & 400 \\
RadGraph & 0.434 & 0.029 & 0.177 & 0.236 & 400 \\
RadGraph F1 & 0.421 & 0.033 & 0.126 & 0.205 & 400 \\
ROUGE-L & 0.404 & 0.048 & 0.079 & 0.219 & 400 \\
GREEN & 0.340 & $-$0.106 & 0.014 & 0.126 & 400 \\
CRIMSON, predicted count & 0.290 & $-$0.065 & $-$0.041 & 0.135 & 400 \\
\midrule
\textbf{CERA-4B, error count} & 0.586 & 0.531 & 0.453 & 0.778 & 400 \\
\textbf{CERA-4B, critical count} & 0.493 & 0.302 & 0.443 & 0.701 & 400 \\
\bottomrule
\end{tabular*}
\par}

Kendall \(\tau_b\) with the adjudicated total within each stratum
(\(n = 150\), 150, and 100 rows; CERA-4B stratum means: gold 0.41, 2.45,
5.48; predicted 0.79, 3.09, 7.07). Conditioning on a stratum changes the distribution and ties of the
outcome, so within-stratum values are not comparable with the pooled
value, and methods should be compared within a column only. The typed count of CRIMSON-GPT is the only comparator whose agreement rises with error burden; it remains below CERA-4B in every stratum and overall.

\clearpage\textbf{Supplementary Table 6. Output quality and cost of CERA-4B}

{\singlespacing\footnotesize
\setlength{\tabcolsep}{4pt}
\begin{tabular*}{\textwidth}{@{\extracolsep{\fill}}ll@{}}
\toprule
Property & Value \\
\midrule
Parse failures & 0 of 400 (all valid JSON, no truncation) \\
Evidence grounding rate & 0.990 \\
Explanation--prediction consistency & 0.913 \\
Distinct concepts emitted & 730 over 1{,}289 error records \\
Mean predicted / adjudicated errors & 3.22 / 2.45 (ratio 1.32) \\
Output length & median 258 tokens per pair (mean 354) \\
Inference configuration & RTX A6000 (48 GB), bf16, merged adapter, greedy decoding, batch 4 \\
\bottomrule
\end{tabular*}
\par}

Characterized on all 400 benchmark rows. The grounding rate is the fraction of emitted evidence quotes that occur verbatim, after normalization of whitespace and case, in the cited report. Explanation--prediction consistency is the fraction of explanations whose leading phrase implies the emitted category, by a fixed ordered set of regular expressions. Non-verbatim quotations
paraphrase the cited sentence rather than fabricate content, and are not
counted as grounded.

\clearpage\textbf{Supplementary Table 7. Per-category agreement of CERA-4B on ReXVal}

{\singlespacing\footnotesize
\setlength{\tabcolsep}{4pt}
\begin{tabular*}{\textwidth}{@{\extracolsep{\fill}}lcccc@{}}
\toprule
Category & Reference mean per pair & GREEN $\tau$ & \textbf{CERA-4B} $\tau$ & 95\% CI \\
\midrule
False finding & 0.42 & 0.611 & 0.654 & 0.580--0.720 \\
Omission & 0.32 & 0.610 & 0.613 & 0.501--0.713 \\
Location & 0.14 & 0.511 & 0.629 & 0.524--0.726 \\
Severity & 0.13 & 0.491 & 0.371 & 0.183--0.528 \\
Comparison & 0.16 & 0.273 & 0.513 & 0.352--0.671 \\
\midrule
\textbf{Total} & 1.17 & 0.746 & 0.784 & 0.709--0.844 \\
\bottomrule
\end{tabular*}
\par}

Kendall $\tau$-b between the number of errors that CERA-4B emitted in each category and the mean clinically significant error count over six radiologists in that category (200 pairs, 50 studies; bootstrap resampling studies, 1,000 resamples). CERA-4B was not trained on chest radiographs. GREEN is scored by its per-subcategory counts over the same pairs. Intervals are those of CERA-4B. ReXVal distinguishes six significant-error categories and CERA-Bench five: ReXVal's spurious-comparison and omitted-comparison categories are both mapped to comparison, and GREEN's subcategories (e) and (f) are collapsed the same way.

\clearpage\textbf{Supplementary Table 8. Error detection on ReXVal against clinically significant errors}

{\singlespacing\footnotesize
\setlength{\tabcolsep}{4pt}
\begin{tabular*}{\textwidth}{@{\extracolsep{\fill}}lccc@{}}
\toprule
System & Precision & Recall & F1 \\
\midrule
GREEN & 0.453 & 0.707 & 0.552 \\
\midrule
\textbf{CERA-4B} & 0.397 & 0.764 & 0.523 \\
\bottomrule
\end{tabular*}
\par}

All emitted errors were matched against the clinically significant reference errors, so an emitted error that corresponds only to a clinically insignificant reference error counts as unmatched. ReXVal reference counts are means over six raters and must be discretized for matching; we rounded to the nearest integer per pair and category, halves upward, giving 246 gold errors against a raw sum of means of 234.3. Count-aware multiset matching by category, micro-averaged over the 200 pairs. Ignoring category and matching on counts alone, GREEN scores 0.617/0.963/0.752 and the reference baseline 0.512/0.984/0.673. The reference baseline has the higher recall at both granularities but the lower precision: it emits 473 errors against GREEN's 384, an over-call of 1.92$\times$ against 1.56$\times$. On the same pairs its rank agreement is $\tau$ = 0.784 against 0.746 for GREEN (Supplementary Table~7); this difference was not tested. GREEN is in-domain on chest radiography and the reference baseline was never trained on it.

\clearpage\textbf{Supplementary Table 9. Reference-format robustness of CERA-4B on chest CT and chest
radiography}

{\singlespacing\footnotesize
\setlength{\tabcolsep}{4pt}
\begin{tabular*}{\textwidth}{@{\extracolsep{\fill}}lcl@{}}
\toprule
 & Chest CT, structured vs prose & Chest radiography, structured vs prose \\
\midrule
$\tau$ structured / prose & 0.787 / 0.774 & 0.332 / 0.450 \\
$\tau$ difference & +0.013 & $-$0.118 \\
\quad 95\% CI & $-$0.016, +0.042 & $-$0.269, $-$0.002 \\
\quad P & 0.40 & 0.09 \\
Per-pair count shift & $-$0.215 & +0.113 \\
\quad 95\% CI & $-$0.415, $-$0.010 & $-$0.231, +0.506 \\
Identical counts & 61.5\% & 64.4\% \\
Spearman $\rho$ between conditions & 0.926 & 0.754 \\
\bottomrule
\end{tabular*}
\par}

CT: 400 rows, 50 source reports, reference reformatted with content fixed.
Chest radiography: 160 pairs, 40 ReXVal studies, structured SRRG
reference with and without section headers. $\tau$ difference is
structured minus prose; count shift is the mean per-pair change in
emitted \emph{K} under the structured reference. Gold on the radiography
side describes the original ReXVal reference, so only the
between-condition contrast is interpretable. Intervals are from 4,000 resamples of source reports on the CT side and studies on the radiography side, carrying all pairs of a sampled source report or study together; P for the $\tau$ difference is from the normal approximation. These contrasts are exploratory and outside the corrected family. Neither $\tau$ difference is significant. On the radiography side the percentile interval marginally excludes zero while the normal-approximation P does not, because that bootstrap distribution is skewed; we read it as no detectable difference. The CT contrast is about one ninth of the radiography contrast.

\clearpage\textbf{Supplementary Table 10. Per-category agreement and error-level detection}

{\singlespacing\footnotesize
\setlength{\tabcolsep}{4pt}
\begin{tabular*}{\textwidth}{@{\extracolsep{\fill}}lccc@{}}
\toprule
Error category & Adjudicated mean per row & GREEN & \textbf{CERA-4B} \\
\midrule
False finding & 0.77 & 0.261 & 0.629 \\
Omission & 1.08 & 0.075 & 0.622 \\
Location & 0.23 & 0.320 & 0.623 \\
Severity & 0.12 & 0.201 & 0.443 \\
Comparison & 0.24 & 0.143 & 0.740 \\
\bottomrule
\end{tabular*}
\par}

{\singlespacing\footnotesize
\setlength{\tabcolsep}{4pt}
\begin{tabular*}{\textwidth}{@{\extracolsep{\fill}}lccc@{}}
\toprule
Method and granularity & Precision & Recall & F1 \\
\midrule
GREEN, category & 0.306 & 0.684 & 0.423 \\
\midrule
\textbf{CERA-4B, category} & 0.587 & 0.748 & 0.658 \\
\textbf{CERA-4B, count only} & 0.716 & 0.912 & 0.802 \\
\bottomrule
\end{tabular*}
\par}

Upper panel: Kendall $\tau$-b with the adjudicated count of each category; GREEN is scored by its per-subcategory counts. Both panels use the 200 rows scored against the structured reference, with intervals from 4,000 resamples blocked by source report. Lower panel: count-aware multiset matching, micro-averaged over pairs. A multiset match does not require the same underlying finding, so detection values are an upper bound on per-error correspondence. Severity rests on 24 adjudicated errors, the smallest category, and the interval of CERA-4B for it is correspondingly wide (0.246--0.621).

\clearpage\section*{Supplementary Note 1. Reference-format robustness on chest radiography}

The CT benchmark tests reference-format robustness by presenting the same reference in structured and prose form (Table 2 of the main text). To test the same property on a second modality, we used the SRRG release of structured MIMIC-CXR findings \cite{srrbert}: 40 of the 50 ReXVal studies appear in its test split, giving 160 candidate pairs per condition. The structured reference (SRRG-S) is SRRG's published text with anatomical section headers; the prose reference (SRRG-U) was derived by us by removing the headers and joining the bullets, so the two conditions hold clinical content fixed and differ only in format (the only tokens removed are header terms). Gold is the ReXVal significant-error count, which was assigned against ReXVal's original free-prose reference, not against SRRG's rewrite; absolute agreement under either SRRG condition is therefore depressed by construction, is not comparable with Supplementary Table 7, and only the contrast between the two conditions is interpretable. The results for CERA-4B on both modalities are given in Supplementary Table 9; every output parsed and none was truncated. Neither contrast is significant, so we report no detectable difference in agreement under either modality and do not claim invariance. The study is small (40 studies) and the prose arm is derived rather than an off-the-shelf benchmark.

\section*{Supplementary Note 2. MedVAL-4B evaluation}

MedVAL-4B \cite{medval} validates generated medical text against a reference, emitting a numbered error list over an 11-category taxonomy and a clinical risk level from 1 to 4. It is a low-rank adaptation of an open-weight 4-billion-parameter model trained on six medical-text tasks, none of which compares chest CT reports. We applied it zero-shot. The released weights are already merged, so the separately shipped adapter was not applied a second time. Prompts were written in the format the model was trained through, with thinking mode off. Its released report-to-impression instruction states that the candidate should be a terse impression, which would excuse omissions, so we wrote a report-to-report instruction instead. Error lines were mapped onto the CERA-Bench taxonomy with the crosswalk in Supplementary Table 11; 67 of 1339 lines (5.0\%) had no analogue and were dropped. No output was truncated, and a risk level was parsed for every pair. Detection scoring used the same count-aware code as for the reference baseline.

Three configurations were run to completion on the prose-reference arm: the training-format prompt with thinking mode off, the same prompt with thinking mode on, and the prompt documented on the model card. On that arm, their error-count agreement was $\tau = 0.480$, 0.437, and 0.412, and their risk-level agreement 0.566, 0.597, and 0.553. The reported pooled results use the training-format prompt with thinking off, which gives MedVAL's highest error-count agreement. Thinking mode on was also run on the structured-reference arm. Pooled over both arms, its risk-level agreement was $\tau = 0.586$ against 0.584 with thinking off, and its error-count agreement 0.470 against 0.498, so the choice of configuration does not change the comparison.

\clearpage\textbf{Supplementary Table 11. Crosswalk from MedVAL-4B error categories to CERA-Bench}

{\singlespacing\footnotesize
\setlength{\tabcolsep}{4pt}
\begin{tabular*}{\textwidth}{@{\extracolsep{\fill}}ll@{}}
\toprule
MedVAL-4B category & CERA-Bench category \\
\midrule
Fabricated claim; misleading justification & False finding \\
Missing claim; missing context & Omission \\
Detail misidentification & Location \\
Overstating or understating intensity & Severity \\
False comparison; missing comparison & Comparison \\
Incorrect recommendation; other & No analogue (dropped) \\
\bottomrule
\end{tabular*}
\par}

\clearpage\textbf{Supplementary Table 12. Models, versions, and software}

{\singlespacing\footnotesize
\setlength{\tabcolsep}{4pt}
\begin{tabular*}{\textwidth}{@{\extracolsep{\fill}}>{\raggedright\arraybackslash}p{0.30\textwidth}>{\raggedright\arraybackslash}p{0.27\textwidth}>{\raggedright\arraybackslash}p{0.37\textwidth}@{}}
\toprule
Role & Model or software & Version and settings \\
\midrule
Candidate generation (benchmark) & Gemini 3.1 Pro & \texttt{gemini-3.1-pro-preview}, high thinking budget \\
Reference sectioning (RadExtract) & Gemini 3 Flash & \texttt{gemini-3-flash-preview}; run May 2026 \\
First-pass LLM annotator & Claude Opus 5 & Release of 14 July 2026; default decoding \\
Training-corpus generation & ChatGPT-Lunar & Default version of August 2026 \\
Criticality labels for training & gpt-5.6-luna & Default decoding \\
CRIMSON-GPT, main and mini & gpt-5.2; gpt-4o-mini & Run May 2026 \\
CT-FineBench judge & Qwen3.5-4B & Greedy decoding \\
Metric implementations & RadEval & 1.0 \\
Reference baseline & CERA-4B (Qwen3.5-4B, LoRA) & Adapter 1.0.0; greedy, bf16 \\
Statistical analysis & Python; SciPy; NumPy & 3.10.12; 1.15.3; 1.26.4 \\
\bottomrule
\end{tabular*}
\par}

Versions and dates of the commercial models are those in effect when each run was made.

\clearpage\section*{Supplementary Figure}

\textbf{Supplementary Figure 1.} Worked example of the reference baseline's output on one benchmark pair. Reference and candidate reports (left) with the evidence sentences highlighted and numbered, and the three errors emitted (right), each typed by category, anatomic region, and criticality, with verbatim quotes from both reports and a free-text explanation. The adjudicated standard for this pair holds three errors, one critical and two minor, and each emitted error matches one of them in category, region, and criticality; the output is the same under the structured form of the reference. The pair was selected for illustration and is not representative of all pairs; aggregate agreement and error-level matching are reported in Table~1 of the main text and Supplementary Table~10.

\begin{center}\includegraphics[width=\linewidth,height=0.7\textheight,keepaspectratio]{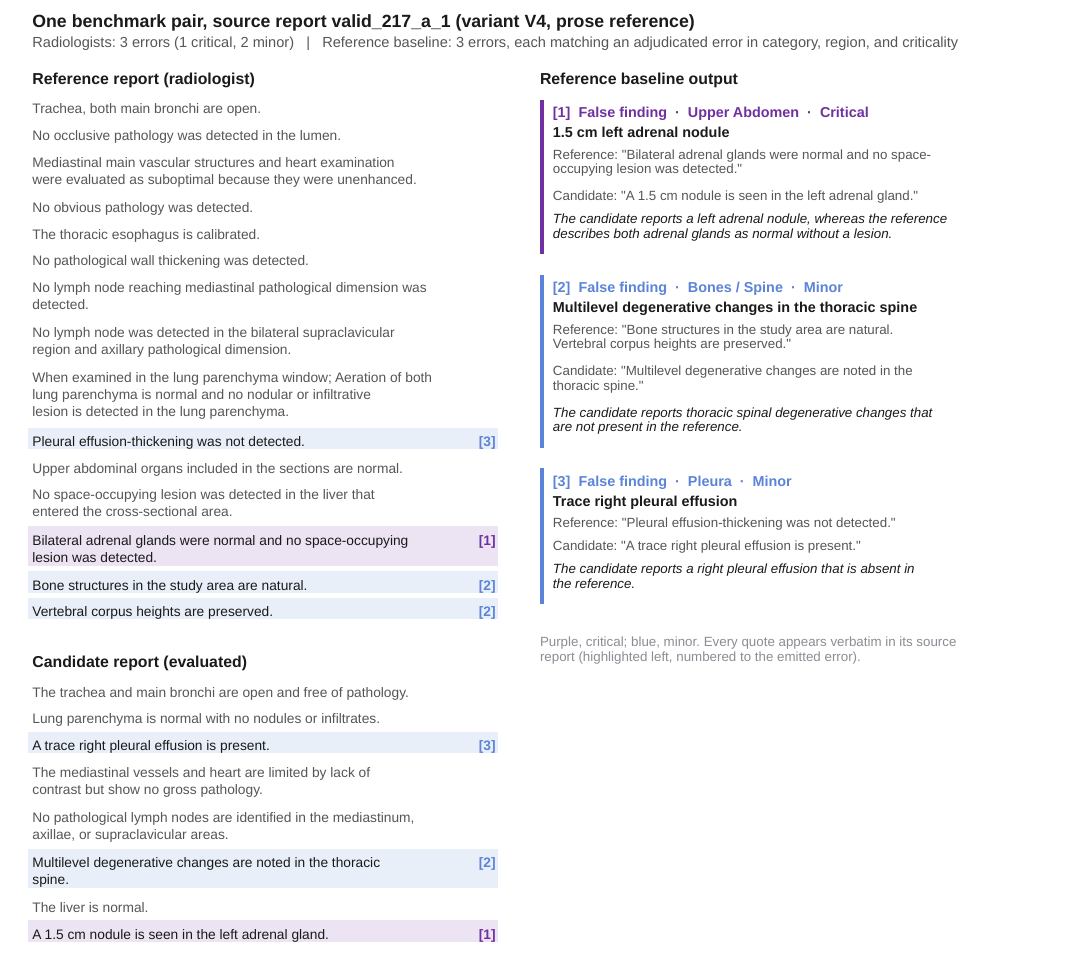}\end{center}

\clearpage
\renewcommand{\refname}{Supplementary References}
\bibliographystyle{unsrtnat}
\bibliography{references}